\documentclass[letterpaper]{article} 
\usepackage[preprint]{aaai2027}  

\usepackage[hyphens]{url}  
\usepackage{graphicx} 
\usepackage{natbib}  
\usepackage{caption} 
\usepackage{times}
\usepackage{helvet}
\usepackage{courier}
\usepackage{amsmath}

\usepackage{booktabs}
\usepackage{multirow}
\usepackage{xcolor}

\usepackage{algorithm}
\usepackage{algorithmic}

\usepackage{newfloat}
\usepackage{listings}
\DeclareCaptionStyle{ruled}{labelfont=normalfont,labelsep=colon,strut=off} 
\floatstyle{ruled}
\newfloat{listing}{tb}{lst}{}
\floatname{listing}{Listing}

\usepackage{booktabs}
\title{From Static Portfolios to Online Switching: Robust MaxSAT Stochastic Local Search with Trajectory-Aware Selection}
\author{
    Furong Ye\textsuperscript{\rm 1}, Jianqiang Wang\textsuperscript{1}, Chuan Luo\textsuperscript{2}, Yi Chu\textsuperscript{3}, Thomas Bäck\textsuperscript{1}, Niki van Stein\textsuperscript{1}
}
\affiliations{
    \textsuperscript{\rm 1}LIACS, Leiden University, \textsuperscript{\rm 2}Beihang University, \textsuperscript{\rm 3}Institute of Software, Chinese Academy of Sciences \\
    \{f.ye, j.wang.87, T.H.W.Baeck, n.van.stein\}@liacs.leidenuniv.nl, chuanluo@buaa.edu.cn, chuyi2020@iscas.ac.cn
    
}

\begin{document}

\maketitle
\begin{abstract}
\begin{quote}
Stochastic Local Search (SLS) solvers are among the most popular and effective approaches for MaxSAT. However, their performance can vary substantially across problem instances or throughout an entire search process, such that it is challenging to obtain a single solver to achieve consistently strong performance across heterogeneous problem instances. We present a framework for robust MaxSAT local search based on diverse portfolio construction and trajectory-aware online algorithm selection (OAS). In practice, we construct complementary configuration-solver portfolios that exhibit distinct performance across problem instances. 
Prediction models have been constructed to estimate the future performance of candidate configurations solely from the search trajectory of solvers, without requiring handcrafted problem-specific features.
The resulting framework supports both one-shot algorithm selection (AS) and repeated online algorithm selection while preserving the internal states of solvers throughout the optimization process.
We have examined our framework on four SLS solvers, testing on both weighted and unweighted tracks. Experimental results show that at least one of the proposed AS and OAS achieves a higher average score than the best individual portfolio configuration in seven of the eight evaluated solver-track scenarios, and OAS can further improves one-shot warm-start AS. These results demonstrate that online trajectory information provides an effective signal for adapting SLS configurations and improving performance robustness across heterogeneous instances.
\end{quote}
\end{abstract}

\section{Introduction}
Stochastic Local Search (SLS) heuristics are among the most effective approaches for many optimization problems, including NP-hard problems and numeric optimization. Algorithm configuration techniques have been commonly applied to ensure competitive performance of those solvers on specific problems instance sets. Nevertheless, the resulting solvers may still exhibit unexpectedly poor performance on heterogeneous problems or previously unseen problem instances, potentially leading to severe consequences in practical applications. Motivated by this limitation, we study the important Maximum Satisfiability (MaxSAT) problem and propose a portfolio-based online algorithm selection framework that improves solver robustness across a large set of problem instances rather than focusing solely on solution fitness. MaxSAT is the optimization variant of the classic Boolean Satisfiability (SAT) problem and aims at finding the maximum number of satisfied clauses~\cite{biere2009handbook}.
Among various solvers developed for MaxSAT, SLS~\cite{CaiLLS16,LeiC18}, which follows an iterative search framework, constitutes an important class of incomplete solvers. Although this paper focuses on SLS for MaxSAT, the proposed techniques can be naturally adapted and support the design of iterative heuristics in other domains such as pseudo-Boolean Optimization (PBO), combinatorial optimization, and numerical optimization.

\emph{Portfolio construction} has been studied to ensure the performance lower bound for SAT and MaxSAT by constructing a set of solver configurations~\cite{xu2008satzilla}, e.g., parameter settings, for a given set of problem instances. Meanwhile, \emph{algorithm selection} aims to choose a promising solver or configuration from a set of candidates. Existing approaches commonly employ machine learning techniques to predict candidate performance based on features of the given problem instance~\cite{kostovska2022per,kerschke2019automated,jankovic2020landscape}. In this paper, we revisit both topics in the context of advanced online algorithm selection, with the goal of ensuring robust performance for SLS solvers across various problem instances.

Classic portfolio construction techniques such as Hydra iteratively apply algorithm configuration (AC) methods to generate new configurations that perform competitively on different problem instances. However, when the training set is large, AC methods generally identify promising configurations through statistical comparisons conducted on a subset of the instances. Although Hydra guides the AC process towards instances on which the current portfolio performs poorly by capping the performance of candidate configurations, existing methods still neglect for instances on which further improvement is difficult to obtain. We address this issue by using sensitivity sampling to select representative subsets of problem instances when constructing portfolios.

Given a problem instance and a portfolio of candidate algorithms, selection (AS) provides as a mechanism for choosing a promising algorithm from the portfolio. Conventional AS methods depend heavily on problem features. However, feature extraction can incur substantial computational and time costs, while defining problem features that accurately reflect the performance of SLS solvers remains challenging. These limitations hinder the generalization and applicability of AS across different problem domains. In this paper, we demonstrate that promising AS decisions can instead be made from the search trajectories of SLS solvers, without requiring additional effort to design or extract problem features.
Furthermore, we demonstrate that the search trajectory analysis can provide useful information throughout the solving process, enabling online algorithm selection (OAS) for SLS solvers. This capability allows the proposed framework to support switching configuration repeatedly, in contrast to the one-shot strategies adopted in existing OAS studies.

Our experimental results demonstrate that the proposed trajectory-aware OAS framework, which is based on portfolio construction, can dynamically configure SLS solvers to achieve significantly more robust performance. Specifically, when applied to four MaxSAT SLS solvers, at least one of AS and OAS matches or outperform the best individual static configuration in seven of the eight evaluated scenarios. Moreover, OAS achieves significantly better rankings than the individual portfolio configurations in four scenarios. In terms of worst-case performance, both AS and OAS also remain competitive with the individual static configurations in the portfolio.

\paragraph{Contributions} Overall, we propose a trajectory-aware OAS framework for MaxSAT SLS solvers. In contrast to existing studies on configuring SLS solvers, such as algorithm configuration and algorithm selection, which aim to identify competitive static settings, our framework further exploits the potential of SLS solvers through online configuration selection. Specifically, our contributions include (1) introducing a sensitivity-based sampling method for portfolio construction, yielding configurations with complementary performance profiles; (2) leveraging search-trajectory analysis for AS and demonstrating that trajectory information provides sufficient insight for learning solver behavior; and (3) developing a trajectory-feature-based OAS framework supporting more than one-shot switching, which achieves robust performance and remains competitive with the entire portfolio comprising multiple static configurations.

\paragraph{Experimental Environment} All experiments were conducted on a server equipped with 2 AMD EPYC 7662 64-cores at 2.00 GHz and 1TGB RAM, under Debian GNU/Linux 12 and gcc 12.2.0. Unless otherwise specified, we used the default setting provided by the referred packages. We evaluated the compared methods using four base solvers on a total of 784 instances with cputime 300s for each.  Further implementation details are available in our repository.

Note that the proposed approaches were trained on the MaxSAT Competition 2024 (mse24) tracks and evaluated on mse23 tracks to assess generalization. Supplementary materials consist of test results, the list of parameters to be tuned for base solvers, SMAC3 settings, and XGBoost settings. 

\section{Preliminaries}

\subsection{MaxSAT and Local Search Solvers} The MaxSAT problem is defined over a set of $n$ Boolean variables $V = \{x_1, x_2, \ldots, x_n\}$. A \emph{literal} $l$ is either a variable $x$ or its negation $\neg x$. A \emph{clause} $c = l_1 \lor l_2 \ldots \lor l_k$ of length $k$ is a disjunction of literals. Given an assignment $\alpha$ that maps each variable in $V$ to a Boolean value, a clause $c$ is satisfied if at least one of its literals evaluates \emph{True}; otherwise, it is falsified. A MaxSAT instance is represented by a conjunctive normal form (CNF) $F = c_1 \land c_2 \land \ldots \land c_m$, where $m$ denotes the number of clauses. The objective of MaxSAT is to find an assignment that maximizes the number of satisfied clauses.
In this paper, we primarily study Partial MaxSAT, in which the clauses are divided into \emph{hard} and \emph{soft} clauses. An assignment $\alpha$ is feasible only if it satisfies all \emph{hard} clauses. We considered both weighted and unweighted MaxSAT. In weighted MaxSAT, each soft clause is associated with a weight $w(c) > 0$, and the objective is to find a feasible $\alpha$ that minimizes the total weights of falsified clauses. In the unweighted MaxSAT, the objective is to find a feasible $\alpha$ that minimizes the number of falsified clauses.

SLS has been widely applied to MaxSAT. It typically follows an iterative optimization process in which new assignments are generated by flipping one or multiple variables $x$ in the current assignment $\alpha$. Variants of MaxSAT SLS solvers primarily differ in their strategies of selecting variable(s) to be flipped. The classic SATLike~\cite{LeiC18,CaiL20} introduced a clause weighting scheme scoring the potential benefits of flipping each variable. Several recent studies, including NuWLS~\cite{ChuCL2023} and USWLS~\cite {chu2024enhancing}, have further improved this approach through enhanced initialization and more effective weighting schemes. Other methods have explored alternative flipping mechanisms. For example, MaxFPS~\cite{Zheng0Z23} employs a farsighted probabilistic sampling method that flips a pair of variables at each iteration. BandMax~\cite{Zheng0Z0LM22}, in contrast, applies a multi-armed bandit framework to select clauses to satisfy and subsequently determines which variable in that clause should be flipped. We use MaxFPS, NuWLS, SATLike, and USWLS as base solvers to evaluate the performance and generalizability of our proposed online algorithm selection approach.

\subsection{Algorithm Configuration and Selection} 
Given an algorithm $A$ and a problem instance set $\{i_1, \ldots\} \subset \mathcal{I}$, 
\textbf{algorithm configuration (AC)}~\cite{LindauerEFBDBRS22} aims at searching a well-performing configuration $\lambda^* \in \Lambda$, i.e., parameter setting, such that
\begin{equation}
\mathbf{\lambda}^* \in \underset{\lambda \in \Lambda}{\arg \min} \  e(\lambda)
\label{eq:ac}
\end{equation}
where $e(\lambda)$ denotes the performance of $A$ with the setting $\lambda$ on $\mathcal{I}$. While a common choice of $e$ is best-found fitness, we also consider another choice of the approximated area under the ECDF curve (AUC)~\cite{hansen2022anytime}, which is an anytime performance measure proven efficient for AC.

In contrast, given a problem instance set $I$ and a set $\mathcal{A} = \{A_1,\ldots\}$ 
of algorithms, the per-instance \textbf{algorithm selection (AS)}~\cite{kerschke2019automated} aims to map any problem instance $i \in \mathcal{I}$ to an algorithm $A \in \mathcal{A}$ such that the corresponding performance obtained by $A$ is optimal according to metric $e$. In this paper, we form the algorithm set of $\mathcal{A}$ by different algorithm configurations $\lambda$.

\textbf{Online algorithm selection (OAS)}, which is also called dynamic AS in some contexts, takes the state $s \in S$ as input and aims to output the optimal algorithm choice $A^* \in \mathcal{A}$. The state $s$ represents the historical performance of algorithms. 
OAS can be seen as a subset of dynamic algorithm configuration~\cite{biedenkapp2020dynamic}, considering only categorical parameters, namely the set of algorithm candidates.

In this paper, we use AC to construct a competitive portfolio of algorithms for MaxSAT. Using this portfolio, we train OAS models that automatically select promising algorithmic configurations and adjust SLS online, aiming to achieve robust performance across various problem instances with an individual dynamic SLS.

\subsection{Performance Metrics}

\textit{Solution Quality Indicator.} Following the scoring scheme adopted in MaxSAT Competitions, for a given problem instance $i$ and a configuration $A$, we define a maximization performance measure of normalized solution-quality \emph{score}:
\begin{equation}
    score : y_{i,A}
=
\min\left\{1,\frac{1+f_i^*}{1+f_{i,A}}\right\},
\label{eq:score}
\end{equation}
where $f_{i,A}$ denotes the objective value of the best solution found using $A$, and let $f_i^*$ denote the prior known best objective value reported by the competition.

\textit{Anytime Performance.} Analyzing the anytime performance of MaxSAT solvers has been introduced by a recent algorithm configuration study~\cite{ye2025better}. It measures ECDF values of a solver regarding a set of optimization times. Given a set of solution fitness $\Phi_i = \{f_{i1}, f_{i2}, \ldots\}$ on a problem instance $i$,  ECDF indicates the number of fitness values in $\Phi_i$ that are not better than the best-found solution fitness $f^A_{t,i}$ of an algorithm $A$ at time $t$,
\begin{equation}
    \text{ECDF}(A, i, t) = \mid \{f \in \Phi_i \mid f \ge f^A_{t,i}\} \mid
    \label{eq:ecdf}
\end{equation}
Considering a set of optimization times $T = \{t_1,\ldots\}$, we can calculate the approximated area under the ECDF curve (AUC) by aggregating the ECDFs across all times $t\in T$. The normalized $\text{AUC}_{ij}^{\text{norm}} \in [0,1]$ of a solver $A$ on instance $i \in \mathcal{I}$ is then obtained as
\begin{equation}
    \text{AUC}_{ij}^{\text{norm}} = \frac{\sum_{ t\in T} \text{ECDF}(A, i, t)}{\mid \Phi_i \mid \times \mid T \mid}
    \label{eq:auc}
\end{equation}
More discussions regarding anytime performance can be found in the reference~\cite{hansen2022anytime}.

\section{Diverse Portfolio Construction}
While a single configuration of algorithms often exhibits bias across many problem instances, we study in this section how to construct a portfolio of configurations to guarantee lower-bound performance on each instance. Practically, we apply SMAC3~\cite{LindauerEFBDBRS22}, a Bayesian Optimization-based package for AC, to obtain competitive configurations. Meanwhile, we adopt the Hydra~\cite{xu2010hydra} approach, iteratively applying SMAC3 to construct a portfolio of MaxSAT SLS configurations.

More precisely, given a MaxSAT solver $A$ and a set of problem instances $\mathcal{I}$, e.g., a MaxSAT competition track, we aim to construct a portfolio of configurations $\Lambda_{\text{p}}=\{\lambda_1,\ldots,\lambda_m\}$, $\exists \lambda^* \in \Lambda_{\text{p}}, \forall i \in \mathcal{I} \text{ such that }\lambda^* \in {\arg \min}_{\lambda \in \Lambda} \  e(\lambda, i),$  where $e(\lambda, i)$ denotes the performance of $\lambda$ on instance $i$.
Following the Hydra procedure, SMAC3 is conducted to search for competitive configurations iteratively, and the final best one are added to the portfolio $\Lambda_{\text{p}}$. For each run of SMAC, the cost of newly obtained configurations is capped by the cost of the portfolio, namely $e'(\lambda_{new},i) = \min e(\lambda,i), \forall \lambda \in \Lambda_{\text{p}} \cup \{\lambda_{new}\}$. We use the negated score and AUC when tuning for minimization.

In this paper, we construct diverse portfolios by varying \emph{the choice of cost metric} and \emph{the selection of training instances} for each SMAC3 run.

\paragraph{The choice of cost metric} The cost metric definition is essentially required when applying SMAC3.
We consider both the best-found fitness within the given time budget and the anytime performance of solvers. The former is a natural choice for tuning MaxSAT solvers, and the latter has been recently proved efficient as an alternative cost metric~\cite{ye2025better}. In practice, we use the MaxSAT competition benchmark as a training set, and the best-found fitness cost metric is the solution quality indicator \textbf{score} in Eq.~\ref{eq:score}, which diminishes the impact of fitness scale across different problem instances.
We consider the best fitness obtained by solvers within a given budget $B$. We set $B=60s$ for each evaluation of configurations visited by SMAC3.
In contrast, the anytime performance metric considers the obtained fitness over a set $T$ of optimization times,
e.g., we choose 50 times within $[0.1, B]$ following a logarithmic scale. Since the optimal fitness is unknown for practical MaxSAT scenarios, we use a modified \textbf{approximated AUC} for the configuration tasks. Specifically, given a set $\Phi_i$ of fitness values obtained for instance $i$, we calculate ECDF values (see Eq.~\ref{eq:ecdf}) obtained by a solver within $t \in T$, and the approximated AUC for instance $i$ is the sum of these values for all $t \in T$. Differently from the original definition of AUC, as shown in Eq.~\ref{eq:auc}, where $\Phi_i$ is a static set, for each run of SMAC3, $\Phi_i$ is initialized by five values linearly chosen from $[f_{0,min}, f_{0,max}]$, where $f_{0,min}$ and $ f_{0,max}$ are the fitness of the best and the worst solutions visited by the first configuration evaluated by SMAC3. During the configuration process, if a better solution is obtained at any configuration visited by SMAC3, its fitness value will be sequentially added to $\Phi_i$. In this way, our approximated AUC is biased towards configurations that can find better best-found fitness values. 
\paragraph{Instance representation and sensitivity analysis} Given a large number of training problem instances, SMAC3 typically evaluates candidate configurations on only a limited number of subsets. This behavior arises naturally from the evaluation mechanism of SMAC3. To improve robustness across most instances in the training set, we therefore provide SMAC3 with a representative subset rather than random sampling. In this section, we employ \emph{sensitivity sampling}, inspired by sensitivity-sampling techniques for clustering~\cite{axiotis2024data}, to select representative MaxSAT instances for constructing the training subset and to update this subset adaptively throughout the Hydra procedure.

In practice, we characterize each instance using the performance of four base solvers. For each pair of instance and solver, we calculate an AUC loss and a normalized fitness gap. In contrast to the tuning procedure, which uses an adaptive target set $\Phi_i$, the AUC calculation used in this sensitivity analysis considers 50 optimization times and 50 target values. The target values are linearly spaced between the worst fitness value obtained by any base solver and the best-known value for the corresponding instance. 
We normalize the resulting AUC by $50 \times 50 = 2{,}500$, yielding $\mathrm{AUC}^{\mathrm{norm}}_{ij} \in [0,1]$. 
The AUC loss of solver $j$ on instance $i$ is defined as $a_{ij} = 1-\mathrm{AUC}^{\mathrm{norm}}_{ij}. $
We set $a_{ij}=1$ if solver $j$ fails to obtain a feasible solution for instance $i$.

Meanwhile, we define the relative fitness gap as $ q_{ij} = \frac{\max\{0,f_{ij}-f_i^\star\}} {|f_i^\star|+1}$,
where $f_{ij}$ is the best fitness obtained by solver $j$ on instance $i$, and $f_i^\star$ is the best-known fitness. To avoid the bias due to the fitness scale, we map it to $[0,1)$ using $g_{ij} = \frac{q_{ij}}{1+q_{ij}}$.
 $g_{ij}=1$ if no feasible solution is obtained.

Each instance $i$ is represented by the performance embedding
$
x_i=\frac{1}{\sqrt{S}} \left(a_{i1},\ldots,a_{iS}, g_{i1},\ldots,g_{iS} \right),
$
where $S$ denotes the number of base solvers. 
Consequently, two instances are close in the embedding space when the base solvers obtain similar AUC loss and fitness gap on them. 

We perform $K$-mediods clustering using the squared Euclidean distance $d(x_i,x_r) = \lVert x_i-x_r\rVert_2^2$, producing $K$ clusters and $K$ corresponding medoids. Each medoid corresponds to an actual problem instance. 

Consider a cluster $C$ with medoid $c$, and let $d_i=\lVert x_i-x_c\rVert_2$ denote the Euclidean distance between an instance $i\in C$ and its medoid. We estimate the variation rate of the AUC loss regarding cluster $C$ as
$$
\lambda_C^a = \mathcal{Q}_{0.95}
\left(
\left\{
\frac{|a_{ij}-a_{cj}|}{d_i+\epsilon}
\;:\;
i\in C,\;
j\in\{1,\ldots,S\}
\right\}
\right),
$$
where $\mathcal{Q}_{0.95}$ denotes the empirical $95\%$ percentile and $\epsilon>10^{-12}$ is a small value preventing division by zero. Let
$
\bar{a}_c=\frac{1}{S}\sum_{j=1}^{S}a_{cj}
$
denote the medoid's mean AUC loss across the base solvers. The AUC sensitivity score of instance $i\in C$ is then
$$
s_{i,\mathrm{AUC}} = \bar{a}_c+\lambda_C^a d_i.
$$

Analogously, we define the variation rate of the fitness gap
$$
\lambda_C^g
=
\mathcal{Q}_{0.95}
\left(
\left\{
\frac{|g_{ij}-g_{cj}|}{d_i+\epsilon}
\;:\;
i\in C,\;
j\in\{1,\ldots,S\}
\right\}
\right) \; ,
$$
$
\text{where }  \bar{g}_c
=
\frac{1}{S}\sum_{j=1}^{S}g_{cj}.
$
The fitness gap sensitivity score of instance $i\in C$ is:
$$
s_{i,g}
=
\bar{g}_c+\lambda_C^g d_i 
$$

The sensitivity scores are normalized separately over all
instances $\mathcal{I}$ by
$
p_{i,\mathrm{AUC}} = \frac{s_{i,\mathrm{AUC}}}{\sum_{r\in\mathcal{I}}s_{r,\mathrm{AUC}}}
\text{ and }
p_{i,g} = \frac{s_{i,g}}{\sum_{r\in\mathcal{I}}s_{r,g}}.
$
Overall, we define
the sensitivity sampling weight for each instance as follows:
$$
p_i=\frac{1}{2}(p_{i,\mathrm{AUC}}+p_{i,g})
$$
These weights are subsequently used for weighted sampling without replacement.

In practice, we construct a subset of $m = 30$ problem instances for each SMAC run with maximal 500 evaluations, including $|C|=5$ mediods, $m_u$ instances on which no improvement has been achieved by previous SMAC runs, and $m - |C| -m_u$  additional instances sampled based on their performance sensitivity weights. Note that $m=30$ is chosen based on the average number of instances evaluated by SMAC runs when configuration solvers for the MaxSAT competition tracks.

\begin{figure}
    \centering
    \includegraphics[trim=0 15 0 5, clip, width=0.85\linewidth]{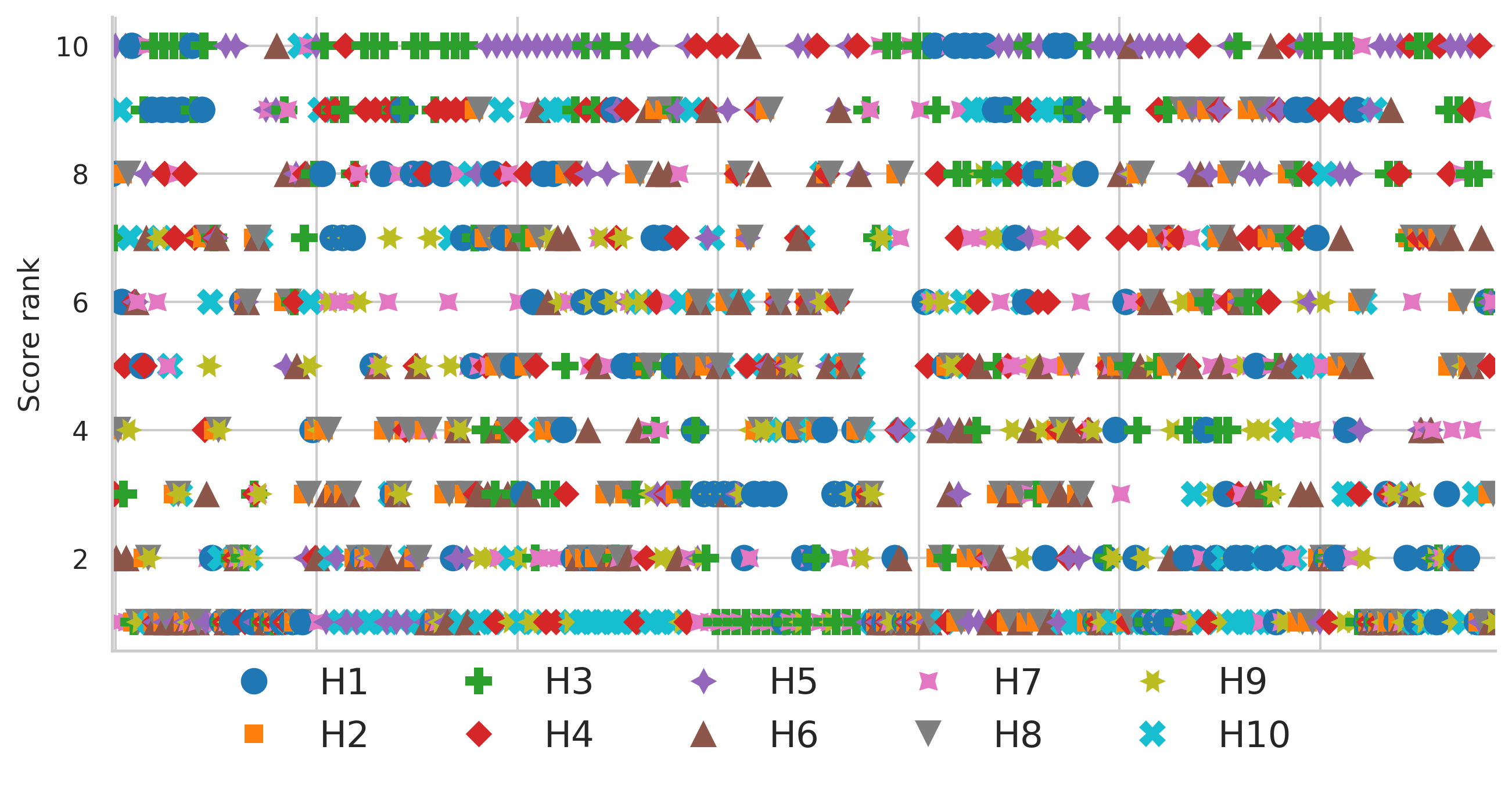}
    \caption{Ranks on mse23-uw of ten portfolio configuration constructed for mse24-uw.
    The bottom line presents the best configurations for each instance.
    }
    \label{fig:portfolio}
\end{figure}

We consider two distinct cost metrics in this section for separate AC runs, aiming to construct diverse configurations. Specifically, we use the two cost metrics, i.e., score and modified AUC, independently to construct two portfolios of five configurations, respectively The usage of AUC has already demonstrated as an effective alternative compared to using score~\cite{ye2025better}. Furthermore, by selecting subset of training instances based on sensitivity sampling in each Hydra iteration, we construct a portfolio by training on mse24 instances. 
The resulting portfolio achieves not worse scores in $75.2\%$ of evaluated trials, i.e., 2360 out of 3136 mse23 instances solver combinations ($784$ instances $\times$ 4 base solvers), compared to random selection. Figure~\ref{fig:portfolio} further presents the ranks of configurations across mse23-uw instances. The results show that individual configurations perform particularly well on different subset of instances, indicating substantial complementarity within the portfolio. 
While the objective of this work is to construct robust SLS based on configuration portfolios that obtain advantages across a wide range of instances, we \textit{aim to construct such portfolio of complementary performance }using the techniques in this section. The distributions of configuration ranks in Figure~\ref{fig:portfolio} illustrate the effectiveness of our diverse portfolio construction.

\section{Trajectory Warm-starting Local Search}
We introduce a trajectory-based warm-starting algorithm selection (AS) framework for MaxSAT SLS solvers. Instead of relying on problem-specific instance features, our approach predicts the performance of candidate configurations solely from the solver's initial search trajectory and select the best one for the remaining optimization process.
We investigate in this section \emph{whether trajectory information alone is sufficient for effective algorithm selection}.

Specifically, given a MaxSAT SLS solver, we conduct the solver with a 10s initial search using a random configuration. Based on this warm-start run, we record the convergence process regarding the best-found solution and extract a set of trajectory features. These features consist of 
\begin{itemize}

\item \textbf{Decision state features:} the candidate configuration, the current decision time $t > 0$, and the remaining time $B-t$, where $B$ denotes the total time budget.

\item \textbf{Solution quality features:} the initial solution fitness and the best-so-far fitness observed at $0.2t$, $0.6t$, and $t$. These are set by infinity values if no feasible solution has been obtained by those times

\item \textbf{Search progress features:} the linear and logarithmic improvement ratios over the entire period $[0,t]$
and three time slots of $[0,0.2t]$, $[0.2t,0.6t]$, and $[0.6t,t]$.
For a time slot $[a,b]$, the improvement ratios are defined as
$
\Delta_{\mathrm{lin}}(a,b)=\frac{f_{i,a}-f_{i,b}}{f_{i,a}+1} \text{ and }
\Delta_{\log}(a,b)=\log(1+f_{i,a})-\log (1+f_{i,b}),
$
respectively, where $f_{i,t}$ denotes the best-found fitness at time $ 0<t<B$.
\item \textbf{Improvement frequency features:}
the number of improvements observed within $[0,t]$, the time when the first feasible solution is obtained, the time elapsed since the latest improvement, and the maximum and mean time intervals between consecutive improvements.

\item \textbf{Feasibility feature:}
a binary indicator identifying whether a feasible solution has been found by $t$.
\end{itemize}

To train the AS model for predicting which solver is the best for the given instance, we execute SLS solvers using a randomly initialized configuration on each problem instance and extract the trajectory features of $10s$ warming start run. Moreover, we evaluate ten candidate configurations on each problem instance with a budget $B=300s$. These configurations are from two Hydra portfolios, each containing five configurations tuned for either score or AUC, respectively.

For each base solver, we trained separate AS models using XGBoost based on trajectory data on 2024 MaxSAT competitions weighted and unweighted anytime tracks (mse24-w and mse24-uw), respectively. We define the prediction target $y_{i,A}$ of configuration $A$ on instance $i$ by the negated score (see Eq.~\ref{eq:score}) for minimization:
The XGBoost models are trained using the following squared-error objective:
$$
\mathcal{L}(\theta)
=
\sum_{i,A}
\left(
\hat y_\theta(\mathbf{x}_{i,A})-y_{i,A}
\right)^2
+\Omega(\theta),
$$
where $\mathbf{x}_{i,A}$ is the feature representation of the observed search trajectory of a candidate configuration $A$, $\hat{y}_{\theta}(\mathbf{x}_{i,A})$ is the corresponding predicted score, and $\Omega(\theta)$ denotes the regularization term for controlling tree complexity. 

During the AS solving process, a solver first performs a 10s warm start. It then evaluates all ten candidate configurations using the 10s search trajectory features and selects the one with the smallest predicted value. The solver subsequently adopts the parameter settings of the selected configurations for the remaining optimization process. Note that the computational cost incurred by the AS model is included in the overall time budget $B$, and only the parameters are updated in the warm-starting AS. The current best found solution and all other solver internal states are preserved. This mechanism therefore allows solvers to switch to promising settings without discarding accumulated search progress, thereby minimizing the overhead of restarting the search.

\begin{figure}[t]
    \centering

    \includegraphics[trim=0 20 0 5, clip, width=0.9\linewidth]{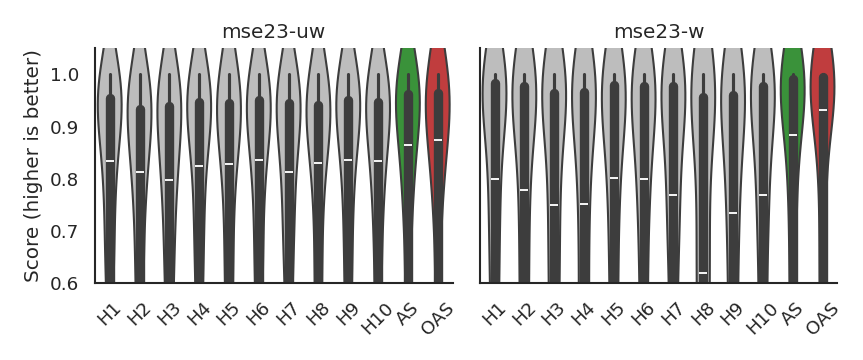}
    \includegraphics[trim=0 20 0 5, clip, width=0.9\linewidth]{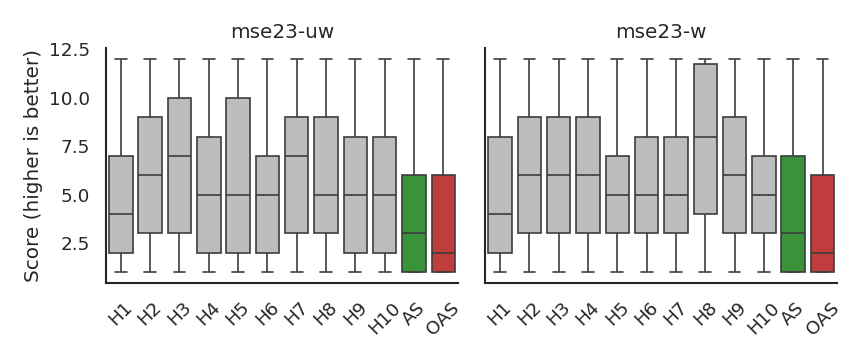}
    
    \caption{The scores (top) and the corresponding ranks (bottom) obtained by the tested solvers on mse23 tracks.}
    \label{fig:overall-score}
\end{figure}

\paragraph{Robust Performance}  We trained the AS models for four MaxSAT SLS solvers using instances from mse24 tracks, and then tested their performance on mse23 tracks. Figure~\ref{fig:overall-score} first compares the overall scores obtained by the solver warm-started with AS models (shown in green), compared to those obtained by the ten configurations constituting the Hydra portfolios. Since averaged scores can be disproportionately affected by instances with fitness values on a large scale, we also provide the corresponding ranks at the bottom. The results show that AS achieves competitive scores and consistently ranks lower than the individual Hydra configurations, especially on the weighted track. One possible explanation is that weighted instances produce greater variation in fitness scales, which makes the training loss more sensitive to performance variance among configurations. 

\begin{figure}[t]
    \centering
    \includegraphics[trim=0 20 0 5, clip, width=0.9\linewidth]{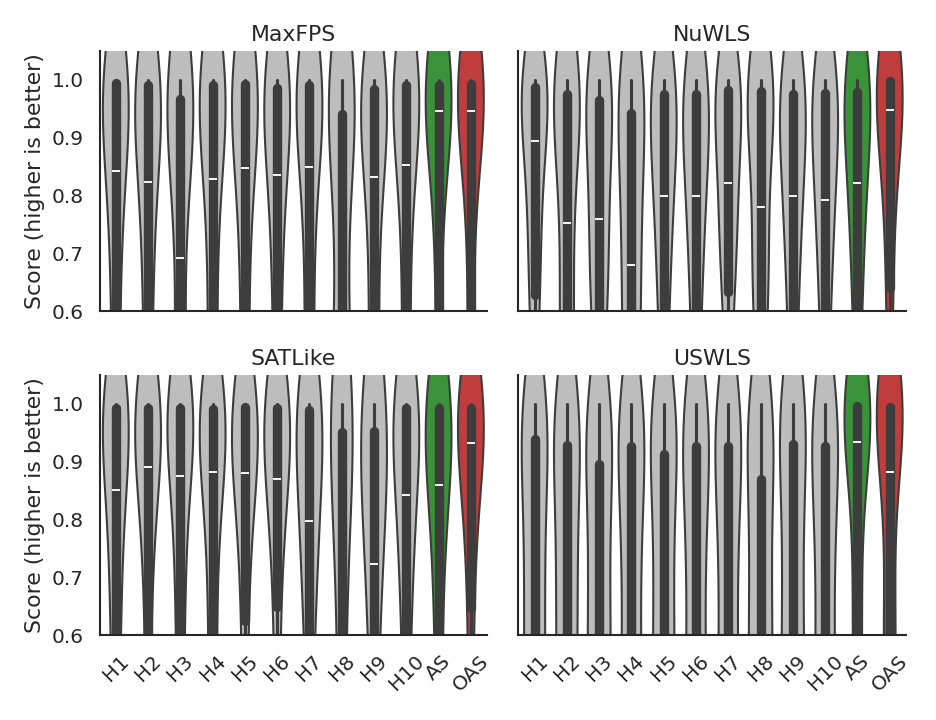}
    \includegraphics[trim=0 20 0 5, clip, width=0.9\linewidth]{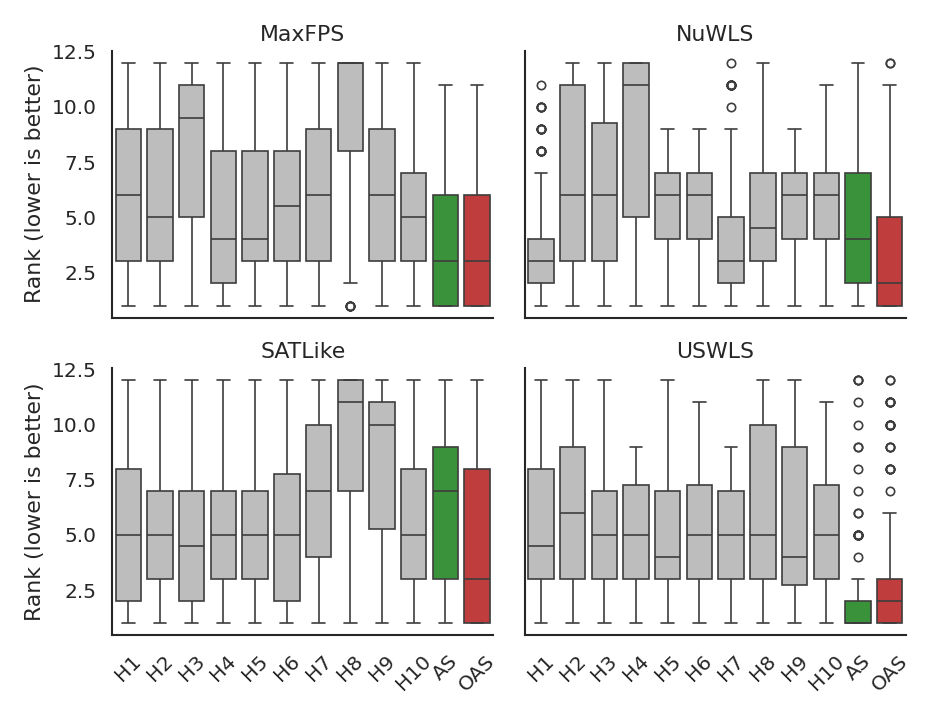}
    \caption{The scores and corresponding ranks of the tested solvers grouped by the base solver on mse23-w.}
    \label{fig:basesolver}
\end{figure}

Figure~\ref{fig:basesolver} presents more detailed comparisons on the mse23-w track regarding each base solver. We observe that the benefits of AS vary across different base solvers. Particularly, one NuWLS configuration is highly competitive on mse23-w, and AS is generally unable to outperform it. However, AS still outperforms several other configurations. For SATLike, several configurations exhibit similar performance, whereas three configurations perform substantially worse. Consequently, the AS model appears to be misled by these poorly performing configurations on the tested track.

Overall, trajectory-based warm-starting AS represents a promising strategy for achieving robust performance across the tested scenarios. Nevertheless, further improvements are required to address specific testbeds where configurations are consistently dominated. 

\section{Online Selection SLS Solvers}
Most recent AS approaches adopt warm-start strategies in which the parameter configuration is adjusted only once during the optimization process~\cite{kostovska2022per,antipov2026switching}. Our warm-starting approach differs from those as it relies exclusively on online search trajectory information and does not require additional problem-specific features.
We extend our warm-starting AS toward \emph{online selection by performing AS periodically throughout the search process.}
We apply a supervised learning approach rather than reinforcement learning (RL), as employed in recent studies~\cite{biedenkapp2020dynamic,xue2022multi,biedenkapp2022theory}, considering that for SLS solvers (1) time-wise performance improvement signals are highly sparse during the convergence process, (2) constructing sufficient training samples for large-scale RL models remains challenging, and (3)  invoking an RL model frequently would introduce substantial computational cost and degrade the performance.

Rather than considering a single AS decision at 10s, we examine a set $T$ of candidate switching times. At each $t \in T$, we extract trajectory features analogous to those for warm-start AS, but computed based on the search trajectory until time $t \in T$.  
Detailed feature definitions follow those presented in the previous section.

To construct training samples, suppose that the best-found solution fitness at $t$ is $f_t$. To estimate the potential performance gain from switching to a configuration $A$, we first identify the time at which the candidate $A$ reaches a fitness no worse than $f_t$, $\tau_A = \min\{\tau:f^A_\tau \le f_t\}$. The alignment approximately matches the convergence states of both the current and candidate configurations. Starting from this matched state, we then estimate the performance achieved by $A$ after additional $h$ seconds by $\hat{f^A}(h) = \min\{f_t,f^A(\min\{\tau_A(t)+h,B\})\}$. The minimum of $f_t$ ensures that switching is not credited with a fitness worse than the best so far. If the candidate solver never reaches $f_t$, its performance is assigned a penalty $\rho >1$ (we set $\rho =2$). 
It is worth noting that two distinct solutions may have identical fitness values. In this paper, we use fitness as the descriptor considering expense of storing and comparing potentially large bit strings. This limitation is expected to be less significant for weighted instances. Moreover, the state of an SLS solver may contain additional information beyond the best-so-far fitness, such as clause weights. Nevertheless, this study primarily investigates the performance achieved when only fitness information is considered.

We consider both short-term and long-term switching gains, i.e., $h \in \{h_s,h_l\}$. $h_s$ denotes the time remaining until next switching point, and $h_l = B-t$ denotes the remaining time until the termination. The training target for switching to $A$ at time $t$ on instance is therefore defined by
$$
y_{A,t,i} = \alpha \frac{\hat{f^A_i}(h_s)}{f_{t,i}+1} + (1-\alpha)\frac{\hat{f^A_i}(h_l)}{f_{t,i}+1},
$$
where $\alpha$ controls the trade-off between short- and long-term performance. We set $\alpha = 0.3$ based on the ablation studies reported in supplementary data. The overall training loss is
$$
\mathcal{L}(\theta)
=
\sum_{i,A,t\in T}
\left(
\hat y_{\theta}(\mathbf{x}_{i,A,t})
-
y_{i,A,t}
\right)^2
+
\Omega(\theta),
$$
where $T$ is a predefined set of potential switching time points, and $\Omega(\theta)$ denotes the regularization term built in XGBoost for controlling tree complexity. We initialize $T$ as \{10,70,130,190,250\} such that, after the initial warm-start decision, a solver will examine candidate configurations approximately every minute. Furthermore, we employ a greedy strategy to introduce additional switching times. Specifically, for each pair of consecutive switching times $t_i$ to $t_{i+1}$, we consider its midpoint $t_c = (t_{i+1} + t_i) / 2, i \in \{1,\ldots, |t|\}$. We then evaluate the average ECDF improvements obtained within $[t_i,t_c]$ across the training set and insert the midpoint that results in the most average ECDF gains into $T$. We add new switching times until there exists a pair of switching times separated by less than $5s$. The final obtained $T$ are provided in our repository.
\begin{table}[!htb]
    \centering
    \begin{tabular}{l|c|cccc}

\hline
& T & AS & OAS & H-Best & H-Median \\
\hline
\multirow{8}{*}{\rotatebox{90}{MaxFPS}} & \multirow{4}{*}{uw} & 0.688 & \textbf{0.700$^*$} & 0.682 & 0.650 \\

& & $0.671$ & $<0.05$  & - & -\\
                  & & (4.111) & \textbf{(3.708)$^*$} & (4.472) & (6.101) \\  
& & $0.502$ & $<0.05$ & -& -\\
\cline{2-6}
& \multirow{4}{*}{w} & \textbf{0.742}$^*$ & 0.737$^*$ & 0.710 & 0.701 \\
& & $<0.05$ & $<0.05$ & -& -\\
     &    & (3.831)$^*$ & \textbf{(3.750)$^*$} & (4.968) & (5.694) \\
     & & $<0.05$ & $<0.05$ & -& -\\

\hline 
\multirow{8}{*}{\rotatebox{90}{NuWLS}}  & \multirow{4}{*}{uw} & 0.801$^*$ & \textbf{0.811$^*$} & 0.797 & 0.756 \\
& & $<0.05$ & $<0.05$ & -& -\\
 & & (3.186)$^*$ &\textbf{ (2.936)$^*$ }& (4.350) & (5.500) \\
 & & $<0.05$ & $<0.05$ & -& -\\
\cline{2-6}
 &\multirow{4}{*}{w} & 0.715$^*$ & \textbf{0.763$^*$} & 0.759 & 0.703 \\
 & & $<0.05$ & $<0.05$ & -& -\\
 &  & (4.945)$^*$ & (3.883)& \textbf{(3.516)} & (5.453) \\
& & $<0.05$ & $0.995$ & -& -\\

\hline
\multirow{8}{*}{\rotatebox{90}{SATLike}}  &\multirow{4}{*}{uw} & 0.705 & 0.645 & \textbf{0.714} & 0.693 \\
& & $0.639$ & $0.982$ & -& -\\
 &  & (4.761) & (4.739)& \textbf{(4.014)} &(5.546) \\
& & $0.050$ & $0.215$ & -& -\\
 \cline{2-6}
 & \multirow{4}{*}{w} & 0.730 & \textbf{0.764} & 0.761 & 0.737 \\
& & $0.050$ & $0.122$ & -& -\\
&  & (6.393)$^*$ & (4.770) & \textbf{(4.746)} & (5.389) \\
& & $<0.05$ & $0.365$ & -& -\\

\hline
\multirow{8}{*}{\rotatebox{90}{USWLS}}  & \multirow{4}{*}{uw}& 0.805 &\textbf{ 0.806} & 0.803 & 0.792 \\
& & $0.358$ & $0.238$ & -& -\\
& & (4.116) & (4.248) & \textbf{(3.645)} & (4.612) \\
& & $0.232$ & $0.458$ & -& -\\

\cline{2-6}
 &\multirow{4}{*}{w}& \textbf{0.759$^*$} & 0.722$^*$ & 0.570 & 0.557 \\
 & & $<0.05$ & $<0.05$ & -& -\\
 &  & \textbf{(2.227)$^*$}& (3.117)$^*$ & (5.031) & (5.289) \\
  & & $<0.05$ & $<0.05$ & -& -\\

\hline

\end{tabular}
    \caption{Average scores and average ranks (in brackets) obtained by AS and OAS mse23-uw and mse23-w, compared to the best (H-Best) and median (H-Median) of ten Hydra configurations. AS, OAS, and H1-H10 are trained and selected on mse24. Following the MaxSAT Competition protocol, each method is evaluated once per instance using a common fixed seed.  The \textbf{best} performance is in bold. Statistical significance between AS/OAS and H-Best was assessed using two-sided paired Wilcoxon signed-rank tests for each scenario, an asterisk $*$ indicates a $p<0.05$.}
\label{tab:score-rank}
\end{table}

\begin{table}[]
    \centering
    \begin{tabular}{l|c|cccc}

\hline
& T & AS & OAS & H-Best & H-Median \\
\hline
\multirow{2}{*}{{MaxFPS}} & {uw}& 0.226 & 0.248 & \textbf{0.250} & 0.224 \\

\cline{2-6}
&{w} &  0.209 & \textbf{0.210} & 0.202 & 0.166 \\

\hline 
\multirow{2}{*}{{NuWLS}}  & {uw}&  0.402 & \textbf{0.427} & 0.394 & 0.342 \\


\cline{2-6}
 &{w} & 0.210 & \textbf{0.323} & 0.318 & 0.174 \\

\hline
\multirow{2}{*}{{SATLike}}  &{uw}  & 0.247 & 0.249 & \textbf{0.296} & 0.273 \\


 \cline{2-6}
 &{w} & 0.248 & 0.278 &\textbf{ 0.304 }& 0.240 \\
\hline
\multirow{2}{*}{{USWLS}}  &{uw}&  0.390 & \textbf{0.404} & 0.394 & 0.367 \\


\cline{2-6}
 &{w}& \textbf{0.388 }& 0.321 & 0.095 & 0.083 \\

\hline

\end{tabular}
    \caption{Average scores on instances where solvers obtain low scores.
    }
\label{tab:low-rank}
\end{table}

We train an XGBoost regressor to minimize the squared prediction error over all the tuples of instance configuration and time. During solving process, a SLS solver applies the OAS model to evaluate ten candidate configurations based on the trajectory collected up to each switching time $t\in T$. The configuration with the smallest predicted target is selected, and the solver will adjust its configuration to the corresponding parameter setting until the next switching time. The computational cost incurred by predicting is included in the time budget $B$, the current solver states are preserved.

\paragraph{Improved Performance} Although warm-start AS has already demonstrated robust performance, our results show that OAS can provide further improvements. As shown in Figures~\ref{fig:overall-score}, OAS achieves better median scores regarding both mse23 weighted and unweighted tracks, while also attaining better median ranks than the compared solvers. Moreover, as shown in Figure~\ref{fig:basesolver}, OAS improves upon AS with particularly strong performance gains for NuWLS and SATLike.

Table~\ref{tab:score-rank} reports the average scores and ranks obtained by AS, OAS, as well as the best and median results among ten Hydra configurations. Across the eight tested scenarios, switching strategies AS or OAS match or outperform the best individual Hydra configuration in seven and four out of eight scenarios regarding average scores and ranks, respectively. 
However, none of four rank advantages comparing H-Best with OAS is significant. Meanwhile, OAS demonstrates significant advantages for its winning scenarios except USWLS on the unweighted track. This behavior indicates that our proposed OAS can construct individual MaxSAT SLS solvers that are comparable or even better than a group of portfolio solvers. 
Moreover, OAS outperforms AS in five of eight scenarios, highlighting the benefit of repeatedly adapting parameter configurations during the optimization process. 
In addition to rank-based analysis across heterogeneous instances, we assess robustness on difficult  instances. Also, OAS significantly outperforms the H-Best configurations in the corresponding winning scenarios ($p<0.05$).
Table~\ref{tab:low-rank} reports the average scores on the 30\% of instances with the lowest median scores across all tested methods, as fitness scale vary among instances. AS and OAS remain competitive with H-Best on this subset, indicating that their benefits are not limited to easy instances. Still, we provide CVaR values, which are averaged the 5\%, 20\% and 30\% least values, in our repository, showing similar performance comparisons.
\section{Conclusions}
We proposed a robust local-search framework for MaxSAT that combines diverse portfolio construction with trajectory-aware OAS. While existing studies primarily focus on identifying static configurations of SLS solvers, our work advances toward dynamic configuration selection, enabling the solver to better exploit its capabilities throughout the search process. Built on a portfolio generated using an enhanced Hydra procedure with sensitivity sampling for selecting instances, the proposed framework supports both one-shot warm-start selection and repeated online configuration switching using only features extracted from search trajectories.

Experiments show that AS or OAS matches or outperforms the best individual static configuration in seven of the eight evaluated solver-track scenarios in terms of average score, while OAS further improves over one-shot AS in five scenarios. These results indicate that search trajectories provide effective signals to improve the robustness of SLS across heterogeneous problem instances.

In future work, we plan to further generalize and refine the proposed framework and release an open-source tool that supports SLS solvers across a broader range of domains. We will also investigate the correlation between instance characteristics and dynamic configuration decisions, aiming at developing interpretable and trustworthy MaxSAT solvers.

\clearpage
\newpage
\bibliography{aaai2027}

@book{biere2009handbook,
  title={Handbook of satisfiability},
  author={Biere, Armin and Heule, Marijn and van Maaren, Hans},
  volume={185},
  year={2009},
  publisher={IOS press}
}

@article{CaiLLS16,
  author       = {Shaowei Cai and
                  Chuan Luo and
                  Jinkun Lin and
                  Kaile Su},
  title        = {New local search methods for partial MaxSAT},
  journal      = {Artificial Intelligence},
  volume       = {240},
  pages        = {1--18},
  year         = {2016},
  url          = {https://doi.org/10.1016/j.artint.2016.07.006},
  doi          = {10.1016/J.ARTINT.2016.07.006},
  bibsource    = {dblp computer science bibliography, https://dblp.org}
}

@inproceedings{LeiC18,
  author       = {Zhendong Lei and
                  Shaowei Cai},
  editor       = {J{\'{e}}r{\^{o}}me Lang},
  title        = {Solving (Weighted) Partial MaxSAT by Dynamic Local Search for {SAT}},
  booktitle    = {Proceedings of the Twenty-Seventh International Joint Conference on
                  Artificial Intelligence},
  pages        = {1346--1352},
  year         = {2018},
  url          = {https://doi.org/10.24963/ijcai.2018/187},
  doi          = {10.24963/IJCAI.2018/187},
  bibsource    = {dblp computer science bibliography, https://dblp.org}
}

@inproceedings{Zheng0Z23,
  author       = {Jiongzhi Zheng and
                  Kun He and
                  Jianrong Zhou},
  editor       = {Brian Williams and
                  Yiling Chen and
                  Jennifer Neville},
  title        = {Farsighted Probabilistic Sampling: {A} General Strategy for Boosting
                  Local Search MaxSAT Solvers},
  booktitle    = {Proceedings of the Thirty-Seventh {AAAI} Conference on Artificial Intelligence}, 
  pages        = {4132--4139},
  year         = {2023},
  url          = {https://doi.org/10.1609/aaai.v37i4.25529},
  doi          = {10.1609/AAAI.V37I4.25529},
  bibsource    = {dblp computer science bibliography, https://dblp.org}
}

@inproceedings{Zheng0Z0LM22,
  author       = {Jiongzhi Zheng and
                  Kun He and
                  Jianrong Zhou and
                  Yan Jin and
                  Chu{-}Min Li and
                  Felip Many{\`{a}}},
  editor       = {Luc De Raedt},
  title        = {BandMaxSAT: {A} Local Search MaxSAT Solver with Multi-armed Bandit},
  booktitle    = {Proceedings of the Thirty-First International Joint Conference on
                  Artificial Intelligence},
  pages        = {1901--1907},
  year         = {2022},
  url          = {https://doi.org/10.24963/ijcai.2022/264},
  doi          = {10.24963/IJCAI.2022/264},
  bibsource    = {dblp computer science bibliography, https://dblp.org}
}

@inproceedings{ChuCL2023,
  author       = {Yi Chu and
                  Shaowei Cai and
                  Chuan Luo},
  editor       = {Brian Williams and
                  Yiling Chen and
                  Jennifer Neville},
  title        = {NuWLS: Improving Local Search for (Weighted) Partial MaxSAT by New
                  Weighting Techniques},
  booktitle    = {Proceedings of the Thirty-Seventh {AAAI} Conference on Artificial Intelligence},
  pages        = {3915--3923},
  year         = {2023},
  url          = {https://doi.org/10.1609/aaai.v37i4.25505},
  doi          = {10.1609/AAAI.V37I4.25505},
  bibsource    = {dblp computer science bibliography, https://dblp.org}
}

@inproceedings{chu2024enhancing,
  title={Enhancing MaxSAT local search via a unified soft clause weighting scheme},
  author={Chu, Yi and Li, Chu-Min and Ye, Furong and Cai, Shaowei},
  booktitle={27th International Conference on Theory and Applications of Satisfiability Testing (SAT 2024)},
  pages={8--1},
  year={2024},
  organization={Schloss Dagstuhl--Leibniz-Zentrum f{\"u}r Informatik}
}

@article{CaiL20,
  author       = {Shaowei Cai and
                  Zhendong Lei},
  title        = {Old techniques in new ways: Clause weighting, unit propagation and
                  hybridization for maximum satisfiability},
  journal      = {Artificial Intelligence},
  volume       = {287},
  pages        = {103354},
  year         = {2020},
  url          = {https://doi.org/10.1016/j.artint.2020.103354},
  doi          = {10.1016/J.ARTINT.2020.103354},
  bibsource    = {dblp computer science bibliography, https://dblp.org}
}

@article{LindauerEFBDBRS22,
  author       = {Marius Lindauer and
                  Katharina Eggensperger and
                  Matthias Feurer and
                  Andr{\'{e}} Biedenkapp and
                  Difan Deng and
                  Carolin Benjamins and
                  Tim Ruhkopf and
                  Ren{\'{e}} Sass and
                  Frank Hutter},
  title        = {{SMAC3:} {A} Versatile Bayesian Optimization Package for Hyperparameter
                  Optimization},
  journal      = {Journal of Machine Learning Research},
  volume       = {23},
  pages        = {54:1--54:9},
  year         = {2022},
  url          = {http://jmlr.org/papers/v23/21-0888.html},
  bibsource    = {dblp computer science bibliography, https://dblp.org}
}

@article{hansen2022anytime,
  title={Anytime performance assessment in blackbox optimization benchmarking},
  author={Hansen, Nikolaus and Auger, Anne and Brockhoff, Dimo and Tu{\v{s}}ar, Tea},
  journal={IEEE Transactions on Evolutionary Computation},
  volume={26},
  number={6},
  pages={1293--1305},
  year={2022},
  publisher={IEEE}
}

@article{kerschke2019automated,
  title={Automated algorithm selection: Survey and perspectives},
  author={Kerschke, Pascal and Hoos, Holger H and Neumann, Frank and Trautmann, Heike},
  journal={Evolutionary computation},
  volume={27},
  number={1},
  pages={3--45},
  year={2019},
  publisher={mIT Press}
}

@incollection{biedenkapp2020dynamic,
  title={Dynamic algorithm configuration: Foundation of a new meta-algorithmic framework},
  author={Biedenkapp, Andr{\'e} and Bozkurt, H Furkan and Eimer, Theresa and Hutter, Frank and Lindauer, Marius},
  booktitle={ECAI 2020},
  pages={427--434},
  year={2020},
  publisher={IOS Press}
}

@inproceedings{xu2010hydra,
  title={Hydra: Automatically configuring algorithms for portfolio-based selection},
  author={Xu, Lin and Hoos, Holger and Leyton-Brown, Kevin},
  booktitle={Proceedings of the AAAI Conference on Artificial Intelligence},
  volume={24},
  number={1},
  pages={210--216},
  year={2010}
}

@inproceedings{ye2025better,
  title={Better understandings and configurations in MaxSAT stochastic local search solvers via anytime performance analysis},
  author={Ye, Furong and Luo, Chuan and Cai, Shaowei},
  booktitle={Proceedings of the AAAI Conference on Artificial Intelligence},
  volume={39},
  number={25},
  pages={27153--27160},
  year={2025}
}

@inproceedings{axiotis2024data,
  title={Data-efficient learning via clustering-based sensitivity sampling: Foundation models and beyond},
  author={Axiotis, Kyriakos and Cohen-Addad, Vincent and Henzinger, Monika H and Jerome, Sammy and Mirrokni, Vahab and Saulpic, David and Woodruff, David P and Wunder, Michael},
  booktitle={Proceedings of the 41st International Conference on Machine Learning},
  volume={235},
  year={2024}
}

@inproceedings{kostovska2022per,
  title={Per-run algorithm selection with warm-starting using trajectory-based features},
  author={Kostovska, Ana and Jankovic, Anja and Vermetten, Diederick and de Nobel, Jacob and Wang, Hao and Eftimov, Tome and Doerr, Carola},
  booktitle={International Conference on Parallel Problem Solving from Nature},
  pages={46--60},
  year={2022},
  organization={Springer}
}

@inproceedings{antipov2026switching,
  title={When Switching Algorithms Helps: A Theoretical Study of Online Algorithm Selection},
  author={Antipov, Denis and Doerr, Carola},
  booktitle={Proceedings of the Genetic and Evolutionary Computation Conference},
  pages={1304--1312},
  year={2026}
}

@article{xue2022multi,
  title={Multi-agent dynamic algorithm configuration},
  author={Xue, Ke and Xu, Jiacheng and Yuan, Lei and Li, Miqing and Qian, Chao and Zhang, Zongzhang and Yu, Yang},
  journal={Advances in Neural Information Processing Systems},
  volume={35},
  pages={20147--20161},
  year={2022}
}

@inproceedings{biedenkapp2022theory,
  title={Theory-inspired parameter control benchmarks for dynamic algorithm configuration},
  author={Biedenkapp, Andr{\'e} and Dang, Nguyen and Krejca, Martin S and Hutter, Frank and Doerr, Carola},
  booktitle={Proceedings of the genetic and evolutionary computation conference},
  pages={766--775},
  year={2022}
}

@article{xu2008satzilla,
  title={SATzilla: portfolio-based algorithm selection for SAT},
  author={Xu, Lin and Hutter, Frank and Hoos, Holger H and Leyton-Brown, Kevin},
  journal={Journal of artificial intelligence research},
  volume={32},
  pages={565--606},
  year={2008}
}

@inproceedings{jankovic2020landscape,
  title={Landscape-aware fixed-budget performance regression and algorithm selection for modular CMA-ES variants},
  author={Jankovic, Anja and Doerr, Carola},
  booktitle={Proceedings of the 2020 Genetic and Evolutionary Computation Conference},
  pages={841--849},
  year={2020}
}
\end{document}